%% file: main.tex
\documentclass[sigconf]{acmart}

\copyrightyear{2026}
\acmYear{2026}
\setcopyright{cc}
\setcctype{by}
\acmConference[SIGSPATIAL '26]{The 34th ACM International Conference on Advances in Geographic Information Systems}{November 03--06, 2026}{Riverside, CA, USA}
\acmBooktitle{The 34th ACM International Conference on Advances in Geographic Information Systems (SIGSPATIAL '26), November 03--06, 2026, Riverside, CA, USA}
\acmDOI{10.1145/3841645.3843337}
\acmISBN{979-8-4007-2950-8/2026/11}

\usepackage{acro}
\input{acronyms}

\usepackage{enumitem}
\setlist[description]{leftmargin = 1em}

\usepackage{subcaption}

\usepackage{tikz}
\usetikzlibrary{arrows.meta}

\usepackage{tabularx}

\begin{document}

\title{aviary: A Modular Framework for ML Inference on~Geospatial~Data}

\author{Marius Maryniak}
\email{marius.maryniak@w-hs.de}
\affiliation{
    \institution{Westphalian University of Applied Sciences}
    \city{Gelsenkirchen}
    \state{North Rhine-Westphalia}
    \country{Germany}
}
\orcid{0009-0009-3125-9596}

\author{Alexander Roß}
\email{alexander.ross@w-hs.de}
\affiliation{
    \institution{Westphalian University of Applied Sciences}
    \city{Gelsenkirchen}
    \state{North Rhine-Westphalia}
    \country{Germany}
}
\orcid{0009-0002-3648-4548}

\author{Tim Barz-Cech}
\email{tim.barz-cech@w-hs.de}
\affiliation{
    \institution{Westphalian University of Applied Sciences}
    \city{Gelsenkirchen}
    \state{North Rhine-Westphalia}
    \country{Germany}
}
\orcid{0000-0001-8688-2419}

\author{Christian Kuhlmann}
\email{christian.kuhlmann@w-hs.de}
\affiliation{
    \institution{Westphalian University of Applied Sciences}
    \city{Gelsenkirchen}
    \state{North Rhine-Westphalia}
    \country{Germany}
}
\orcid{0009-0008-5128-3748}

\renewcommand{\shortauthors}{Maryniak et al.}

\begin{abstract}
    \input{sections/abstract}
\end{abstract}



\maketitle

\input{sections/introduction}
\input{sections/background-related-work}
\input{sections/framework}
\input{sections/application-scenarios}
\input{sections/conclusion-future-work}

\begin{acks}
    \input{sections/acknowledgements}
\end{acks}

\bibliographystyle{ACM-Reference-Format}
\bibliography{main-bibtex}

\end{document}

%% file: acronyms.tex
\DeclareAcronym{aoi}{
    short = AOI,
    long = Area of Interest,
}

\DeclareAcronym{api}{
    short = API,
    long = Application Programming Interface,
}

\DeclareAcronym{bmwsb}{
    short = BMWSB,
    long = {German Federal Ministry for Housing, Urban Development and Building},
}

\DeclareAcronym{cli}{
    short = CLI,
    long = Command-Line Interface,
}

\DeclareAcronym{crs}{
    short = CRS,
    long = Coordinate Reference System,
}

\DeclareAcronym{cv}{
    short = CV,
    long = Computer Vision,
}

\DeclareAcronym{gis}{
    short = GIS,
    short-plural = ,
    long = Geographic Information System,
}

\DeclareAcronym{gsd}{
    short = GSD,
    long = Ground Sampling Distance,
}

\DeclareAcronym{ml}{
    short = ML,
    long = Machine Learning,
}

\DeclareAcronym{rvr}{
    short = RVR,
    long = Regional Association Ruhr,
}

%% file: sections/abstract.tex
Geospatial data has become increasingly available, while advances in \ac{ml} have substantially improved the ability to derive meaningful insights from such data.
However, the operationalization of geospatial \acs{ml} models remains inefficient and fragmented.
It often relies on redundant application-specific implementations that address data access, model execution, and other geospatial and \acs{ml}-related processing steps without standardized and reusable abstractions.

To address these challenges, we propose aviary, a modular framework for geospatial \acs{ml} inference.
Aviary provides domain-specific abstractions consisting of core types that represent geospatial data, reusable components that operate on these core types, and configurable pipelines that orchestrate the execution of these components.
The framework is agnostic to specific tasks, modalities, and \acs{ml} backends.
It includes commonly required functionality such as reading and writing raster and vector data as well as \acs{ml}-related pre- and postprocessing.
Furthermore, it supports the integration of custom functionality through extensibility mechanisms.
Both programmatic and non-programmatic interaction are supported through a high-level Python \ac{api} and a configuration-driven \ac{cli}, respectively.
Four application scenarios illustrate the applicability of the framework.
Aviary is open source and available on GitHub: \url{https://github.com/geospaitial-lab/aviary}.

%% file: sections/introduction.tex
\section{Introduction}
\label{sec:introduction}

Geospatial data---such as aerial and satellite imagery---represents an increasingly valuable resource across a wide range of domains, including urban planning, environmental monitoring, infrastructure management, and public administration \cite{dritsas25, mai25, xiong25}.
In recent years, such data has become significantly more available and accessible \cite{dritsas25}.
At the same time, rapid advances in \ac{ml}---and \ac{cv} in particular---have substantially improved the ability to derive meaningful insights from geospatial data \cite{boutayeb25, kazanskiy25, trigka25}.
Examples include land-cover and building-footprint segmentation, object detection, as well as multi-temporal analysis for monitoring spatiotemporal dynamics \cite{dritsas25, mai25}.

Recent years have also seen the emergence of specialized \ac{ml} frameworks and libraries that focus on facilitating the development and training of models in this domain \cite{cheetham17, gomes25, stewart22, stewart25}.
However, the operationalization of such models remains inefficient and fragmented \cite{stewart25}.
Their practical application often relies on ad hoc solutions that are tightly coupled to specific tasks, modalities, and \ac{ml} backends \cite{stewart25}.
As a consequence, significant effort is repeatedly spent on implementing and orchestrating data access, model execution, and other geospatial and \ac{ml}-related processing steps, rather than on the analytical objectives themselves.
The lack of standardized and reusable abstractions complicates the transition from experimental prototypes to robust operational systems and hinders the broader adoption of geospatial \ac{ml} solutions.

To address the resulting gap between methodological advances and practical deployment, we propose \textit{aviary}~\footnote{Aviary is open source and available on GitHub: \url{https://github.com/geospaitial-lab/aviary}. This paper is based on version 1.9.0.}, a modular framework for geospatial \ac{ml} inference that provides (1) \textit{core types}, (2) \textit{components}, and (3) \textit{pipelines}, while remaining agnostic to specific tasks, modalities, and \ac{ml} backends.
It includes components for commonly required functionality such as reading and writing raster and vector data as well as \ac{ml}-related pre- and postprocessing, and can be extended with custom functionality.

%% file: sections/background-related-work.tex
\section{Background \& Related Work}
\label{sec:background-related-work}

Geospatial \ac{ml} inference refers to the application of trained \ac{ml} models to geospatial data.
For operational use, model execution is embedded within a broader sequence of operations that includes data access, pre- and postprocessing, and exporting predictions.

Since large spatial extents cannot typically be processed in a single forward pass, inference is commonly performed by dividing an \ac{aoi} into smaller tiles that can be processed iteratively and independently before being reassembled into a coherent output \cite{huang19}.
For dense prediction tasks, limited spatial context may lead to artifacts at tile borders \cite{huang19}.
To address this, inference is often performed using buffered inputs, where tiles are extended beyond their target region.
After model execution, predictions can be clipped back to the original tile extent.
For downstream processing and integration into \acp{gis}, results are often exported as georeferenced raster or vector data.

\ac{ml} backends such as PyTorch \cite{ansel24} or ONNX Runtime \cite{onnxruntime21} facilitate efficient execution of models, but do not include tools for their full operationalization.
Beyond these backends, specialized \ac{ml} frameworks and libraries have evolved to handle some of the domain-specific requirements of geospatial data.
TorchGeo \cite{stewart22} implements common geospatial datasets as well as sampling strategies and transforms for them, while offering no functionality for the operational use of models.
TerraTorch \cite{gomes25} extends TorchGeo with configurable end-to-end training capabilities and tile-based inference, which is only directly supported for models trained with TerraTorch.
RasterVision \cite{cheetham17}---the most closely related work---provides configurable pipelines for preparing training datasets, training and evaluating models, as well as using trained models for inference.
However, its functionality is tightly coupled to fixed pipelines for predefined tasks, and tile-based inference for models not trained with RasterVision requires significant implementation effort.

Existing approaches either impose requirements on \ac{ml} backends or are tightly coupled to predefined tasks, while also focusing primarily on model training.
A framework focused on the operationalization of arbitrary geospatial \ac{ml} models should offer freely composable and reusable functionality that is not limited to any specific task, modality, or \ac{ml} backend.
Therefore, unified abstractions are needed for data access, processing steps, and the interface between them, as well as an underlying orchestration mechanism.
While the framework should primarily focus on tile-based processing, providing non-tile-based geospatial operations removes the need for further processing of model outputs in secondary software.

%% file: sections/framework.tex
\section{Framework}
\label{sec:framework}

The previously identified requirements inform the design of aviary.
Users interact with the framework through either the Python \ac{api} or the \ac{cli}, which provide programmatic and non-programmatic interaction, respectively.
While the Python \ac{api} exposes the framework's functionality directly, the \ac{cli} serves as a lightweight wrapper that relies on the same abstractions and underlying implementations, enabling configuration-driven use.

The internal structure of the Python \ac{api} is organized into a set of collaborating subsystems that correspond to the principal responsibilities of the framework.
Central to this structure is the \texttt{pipeline} subsystem, which orchestrates the execution of components.
Specialized subsystems---namely \texttt{tile} and \texttt{vector}---provide these components for tile-based and vector-based processing.
Underlying these subsystems, the \texttt{core} subsystem provides shared data abstractions that are used across all subsystems.

\subsection{Core Types}

The core types define shared data abstractions that provide a unified representation of geospatial data throughout the framework.
In order to keep the data abstractions lightweight, all core types are \ac{crs}-agnostic and treat coordinates as numeric values in a projected \ac{crs}.
This places responsibility for \ac{crs} consistency on the user at import and export boundaries.
Beyond mere data representation, each core type exposes a set of dedicated methods to reduce implementation effort for common operations such as instantiation, modification, and conversion.

\begin{description}
    \item[\texttt{BoundingBox}]
        The \texttt{BoundingBox} type represents the spatial extent of a rectangular \ac{aoi} given its minimum and maximum coordinates.
    \item[\texttt{Grid}]
        The \texttt{Grid} type represents the spatial extent of an \ac{aoi} as a tiled discretization given a set of tile origin coordinates and a uniform tile size.
        It can be partitioned to enable scalable processing across compute resources.
        Within the framework, \texttt{Grid} serves as the data abstraction for \acp{aoi} in tile-based processing.
    \item[\texttt{Tiles}]
        The \texttt{Tiles} type represents a batch of tiles as a composition of channels together with their spatial extent given a set of tile origin coordinates and a uniform tile size.
        Within the framework, \texttt{Tiles} serves as the data abstraction for tile-based data of various modalities, providing a unified interface for exchange between components in tile-based processing.
        For semantic consistency, a type alias \texttt{Tile} is provided for single-tile cases.

        Each channel represents a specific modality that can be expressed in a tile-based manner together with a name conveying its semantic meaning and an associated buffer size.
        The separation of tiles and channels enables flexible composition of tiled data, allowing a single \texttt{Tiles} instance to aggregate heterogeneous modalities, such as raster and vector data, or channels with differing buffer sizes or \acp{gsd}.
        This design further supports multi-temporal data by representing the temporal dimension as separate channels.
        The only shared property across channels within a \texttt{Tiles} instance is their spatial extent, which ensures a consistent spatial reference across arbitrary compositions.
        The actual data of a channel is not georeferenced---spatial context is provided solely by the enclosing tile through its origin coordinates and tile size.

        The framework provides three implementations of the \texttt{Channel} type:
        \texttt{RasterChannel} for batched raster data as NumPy \cite{harris20} \texttt{nd\allowbreak array} representations, \texttt{VectorChannel} for batched vector data as GeoPandas \cite{fleischmann26} \texttt{GeoDataFrame} representations, and \texttt{Object\allowbreak Channel} for batched object detection results.
        The corresponding \texttt{Object} type of the latter represents a single object detection result and serves as the underlying data abstraction.
    \item[\texttt{Vector}]
        The \texttt{Vector} type represents vector data as a composition of layers.
        Within the framework, \texttt{Vector} serves as the data abstraction for non-tiled vector data, providing a unified interface for exchange between components in vector-based processing.

        Each layer---implemented as the \texttt{VectorLayer} type---represents vector data as GeoPandas \texttt{GeoDataFrame} representations togeth\-er with a name conveying its semantic meaning.
        Conceptually, \texttt{Vector} follows the same aggregation principle as \texttt{Tiles}, but is exclusively used for non-tiled vector data.
\end{description}

\subsection{Components}

\input{tables/component-categories}

The components constitute the modular building blocks of the framework and operate on the core types, in particular \texttt{Tiles} and \texttt{Vector}, which provide a unified interface for data exchange between components.
Each component encapsulates a data source or processing step exposing a callable interface.
Components can be either concrete implementations or composite components that encapsulate multiple components into a single one, enabling nested sequential and parallel processing graphs.
These components can then be composed into pipelines for end-to-end execution.
Furthermore, all components support creation from declarative configurations, enabling them to be specified as part of pipeline configurations.

The framework distinguishes between categories of components for tile-based and vector-based processing, which conceptually follow the same underlying processing model: A data source provides a typed output that is subsequently passed through a sequence of processing steps, each receiving a typed input and returning a typed output.
This structural symmetry allows both processing categories to be composed, configured, and orchestrated in a uniform manner.
By relying on a generic callable interface rather than a task- or backend-specific abstraction, the framework enables geospatial \ac{ml} inference to be expressed as a processing pipeline, independent of a specific task, modality, or \ac{ml} backend.
\autoref{tab:component-categories} provides an overview of the component categories and representative implementations.

To support iterative processing over an \ac{aoi} in tile-based processing, the framework provides two utility components---namely \texttt{TileSet} and \texttt{TileLoader}---which are orchestrated at pipeline level and adopt the dataset and data loader pattern established by PyTorch:
The \texttt{TileSet} yields a \texttt{Tile} instance for each tile in a \texttt{Grid} instance using a \texttt{TileFetcher}, and the \texttt{TileLoader} collates these \texttt{Tile} instances into a batch and yields the resulting \texttt{Tiles} instance.

\subsection{Pipelines}

\input{figures/pipelines}

The pipelines orchestrate the execution of the components by composing the underlying data sources and processing steps.
Similarly to components, pipelines support creation from declarative configurations.
The framework provides three pipeline categories, distinguished by the processing model they use.

\begin{description}
    \item[\texttt{TilePipeline}]
        The \texttt{TilePipeline} composes a \texttt{TileLoader} and a \texttt{TilesProcessor} into an executable pipeline, as shown in \autoref{fig:tile-pipeline}.
        Since tile-based processing requires iterating over an \ac{aoi}, the \texttt{TilePipeline} iterates over the tiles of a \texttt{Grid} instance, fetching each \texttt{Tile} instance via a \texttt{TileFetcher}, collating them into a \texttt{Tiles} instance via the \texttt{TileLoader}, and forwarding each \texttt{Tiles} instance to the \texttt{TilesProcessor}.
    \item[\texttt{VectorPipeline}]
        The \texttt{VectorPipeline} composes a \texttt{VectorLoad\allowbreak er} and a \texttt{VectorProcessor} into an executable pipeline, as shown in \autoref{fig:vector-pipeline}.
        Conceptually, it loads a \texttt{Vector} instance via the \texttt{VectorLoader} and forwards it to the \texttt{VectorProcessor}.
        In contrast to the \texttt{TilePipeline}, the \texttt{VectorPipeline} operates on the complete data in a single pass.
    \item[\texttt{CompositePipeline}]
        The \texttt{CompositePipeline} composes multiple pipelines into a single pipeline, executing each contained pipeline in sequence.
        This enables multi-stage processing that covers tile-based as well as vector-based processing.
\end{description}

\subsection{Command-Line Interface}

In addition to the Python \ac{api}, the framework provides a \ac{cli} for non-programmatic interaction, supporting the creation and validation of pipeline configurations as well as the execution of the corresponding pipelines.
Internally, the \ac{cli} serves as a lightweight wrapper around the Python \ac{api} that loads configuration files, instantiates the corresponding pipelines and components from their configurations, and invokes the requested functionality.
The configuration files used in the framework are YAML-based and declaratively specify the configuration of a pipeline and its components in accordance with their configuration schemas.

\subsection{Extensibility}

To maintain a clear separation between the framework's built-in functionality and custom functionality required for a specific application scenario, the framework provides various extensibility mechanisms.
Specifically, they enable users to integrate custom modalities, data sources, or processing steps.
A custom modality requires an implementation of the \texttt{Channel} type.
A custom component requires an implementation conforming to the corresponding interface, depending on the processing category---a \texttt{TileFetcher} or \texttt{VectorLoader} for a custom data source, and a \texttt{TilesProcessor} or \texttt{VectorProcessor} for a custom processing step.
In particular, an \ac{ml} model is integrated into the framework as a custom processing step, allowing arbitrary models---regardless of task, modality, or \ac{ml} backend---to be incorporated into a pipeline.
Furthermore, model-specific pre- and postprocessing steps can be integrated analogously as additional processing steps and subsequently composed with the model itself into a single composite component.

%% file: tables/component-categories.tex
\begin{table*}
\caption{Overview of the component categories.}
\label{tab:component-categories}
\footnotesize
\begin{tabularx}{\textwidth}{l>{\raggedright\arraybackslash\hsize=0.78\hsize}X>{\raggedright\arraybackslash\hsize=1.22\hsize}X}
\toprule
\textbf{Component Category} & \textbf{Description} & \textbf{Representative Implementations} \\
\midrule
\texttt{TileFetcher} & Fetches and returns a \texttt{Tile} instance. & \texttt{WMSFetcher}, \texttt{GPKGFetcher}, \texttt{CompositeFetcher} \\
\texttt{TilesProcessor} & Receives a \texttt{Tiles} instance, processes it, and returns the resulting \texttt{Tiles} instance. & \texttt{NormalizeProcessor}, \texttt{StandardizeProcessor}, \texttt{RasterizeProcessor}, \texttt{VectorizeProcessor}, \texttt{RasterExporter}, \texttt{VectorExporter}, \texttt{ObjectExporter}, \texttt{SequentialCompositeProcessor}, \texttt{ParallelCompositeProcessor} \\
\midrule
\texttt{VectorLoader} & Loads and returns a \texttt{Vector} instance. & \texttt{BoundingBoxLoader}, \texttt{GPKGLoader}, \texttt{CompositeLoader} \\
\texttt{VectorProcessor} & Receives a \texttt{Vector} instance, processes it, and returns the resulting \texttt{Vector} instance. & \texttt{ClipProcessor}, \texttt{MapFieldProcessor}, \texttt{RenameFieldsProcessor}, \texttt{QueryProcessor}, \texttt{VectorExporter}, \texttt{SequentialCompositeProcessor}, \texttt{ParallelCompositeProcessor} \\
\bottomrule
\end{tabularx}
\end{table*}

%% file: figures/pipelines.tex
\begin{figure}
\centering

\begin{subfigure}{0.45\textwidth}
\centering
\input{figures/tile-pipeline}
\Description{Block diagram with two blocks: TileLoader and TilesProcessor. An arrow labeled yields Tiles points from TileLoader to TilesProcessor.}
\caption{Block diagram of the \texttt{TilePipeline}.}
\label{fig:tile-pipeline}
\end{subfigure}

\medskip

\begin{subfigure}{0.45\textwidth}
\centering
\input{figures/vector-pipeline}
\Description{Block diagram with two blocks: VectorLoader and VectorProcessor. An arrow labeled Vector points from VectorLoader to VectorProcessor.}
\caption{Block diagram of the \texttt{VectorPipeline}.}
\label{fig:vector-pipeline}
\end{subfigure}

\Description{Figure with two subfigures showing block diagrams of the TilePipeline and the VectorPipeline.}
\caption{Block diagrams of the pipeline categories.}
\label{fig:pipelines}
\end{figure}
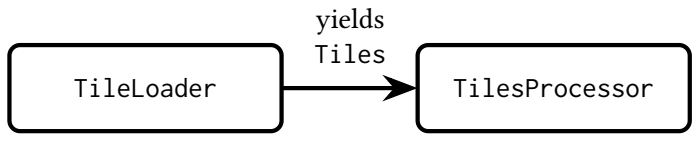
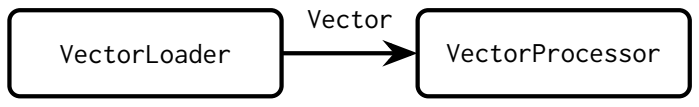

%% file: figures/tile-pipeline.tex
\begin{tikzpicture}[
    scale = 0.6,
    transform shape,
    thick,
    box/.style = {
        draw,
        rounded corners = 2pt,
        minimum width = 3cm,
        minimum height = 3em,
    },
    > = Stealth,
]
\node[box] (tl) at (0,0) {\texttt{TileLoader}};
\draw[->] (tl.east) -- (3,0)
    node[midway, above = 0.5em, align = center] {yields\\ \texttt{Tiles}};
\node[box] (tp) at (4.5,0) {\texttt{TilesProcessor}};
\end{tikzpicture}

%% file: figures/vector-pipeline.tex
\begin{tikzpicture}[
    scale = 0.6,
    transform shape,
    thick,
    box/.style = {
        draw,
        rounded corners = 2pt,
        minimum width = 3cm,
        minimum height = 3em,
    },
    > = Stealth,
]
\node[box] (vl) at (0,0) {\texttt{VectorLoader}};
\draw[->] (vl.east) -- (3,0)
    node[midway, above = 0.5em, align = center] {\texttt{Vector}};
\node[box] (vp) at (4.5,0) {\texttt{VectorProcessor}};
\end{tikzpicture}

%% file: sections/application-scenarios.tex
\section{Application Scenarios}
\label{sec:application-scenarios}

Four application scenarios are provided in the supplementary materials~\footnote{Supplementary materials---including further descriptions, configuration files, and notebooks---are available on GitHub: \url{https://github.com/geospaitial-lab/aviary-ACM-SIGSPATIAL-2026}.} to illustrate the applicability of the framework.
They cover a representative range of tasks, modalities, and \ac{ml} backends across all three pipeline categories.
These scenarios utilize aerial imagery to monitor vegetation without the use of \ac{ml} and create a dataset for training a segmentation model to detect building footprints, as well as analyze land cover using a segmentation model and detect vehicles using an object detection model.
Despite their heterogeneity, all application scenarios follow the same concepts of data sources, processing steps, and pipelines, with most of the components used being built-in ones---with the latter two scenarios simply requiring custom \texttt{TilesProcessor} components that wrap the model.
This consistency illustrates that the proposed abstractions facilitate the development and deployment of geospatial \ac{ml} solutions, especially by reducing the required implementation effort.

%% file: sections/conclusion-future-work.tex
\section{Conclusion \& Future Work}
\label{sec:conclusion-future-work}

We presented aviary, a modular framework that expresses geospatial \ac{ml} inference as a generic processing pipeline through a small set of intuitive abstractions that applied consistently across four application scenarios covering general processing and \ac{ml} inference with different tasks, modalities, and \ac{ml} backends.

However, the framework has several limitations:
The built-in functionality is tailored to the analysis of aerial imagery---point clouds, for example, are not supported as a modality.
Arbitrary directed acyclic graphs are not supported, although the application scenarios illustrate that sequential processing is sufficient in practice.
Further orchestration required for distributed execution is not provided, and vector-based processing operates on the complete data in a single pass, which may become a limiting factor for large vector data.

Future work will primarily address these limitations and provide a quantitative evaluation of the framework's overhead and scalability, to broaden the capabilities of aviary and foster its adoption within the geospatial \ac{ml} community.

%% file: sections/acknowledgements.tex
This work was funded by the City of Gelsenkirchen through its participation in the Model Projects Smart Cities funding program of the \grantsponsor{bmwsb}{\ac{bmwsb}}{https://www.bmwsb.bund.de}.
The initial development of aviary as an alpha version was funded by the \grantsponsor{rvr}{\ac{rvr}}{https://www.rvr.ruhr}.